%% file: main.tex
\documentclass[journal]{IEEEtran}

\usepackage{siunitx}
\usepackage{csquotes}
\usepackage{amsmath}
\usepackage{amssymb}
\usepackage[T1]{fontenc}
\usepackage{xcolor}
\usepackage[normalem]{ulem}
\usepackage[hidelinks]{hyperref}
\usepackage[capitalize, noabbrev]{cleveref}
\usepackage{graphicx}
\usepackage{booktabs}

\usepackage{cuted}

\usepackage{algorithm}
\usepackage{algpseudocode}
\usepackage{cite}
\usepackage{tikz}
\usetikzlibrary{positioning, arrows.meta, calc, backgrounds}

\definecolor{gnnyellow}{HTML}{fbbc05}
\definecolor{binargray}{HTML}{E1E3E6}
\definecolor{projblue}{HTML}{b1cdfa}
\definecolor{feasblue}{HTML}{4285f4}
\definecolor{flowgreen}{HTML}{34a853}
\definecolor{lossgray}{HTML}{F0F1F3}

\definecolor{yellow400}{RGB}{252, 201, 52}
\definecolor{yellow300}{RGB}{253, 214, 99}
\definecolor{yellow200}{RGB}{253, 226, 147}

\definecolor{green800}{RGB}{19, 115, 51}
\definecolor{green500}{RGB}{52, 168, 83}
\definecolor{green400}{RGB}{91, 185, 116}
\definecolor{green300}{RGB}{129, 201, 149}
\definecolor{green200}{RGB}{168, 218, 181}

\definecolor{blue900}{RGB}{23, 78, 166}
\definecolor{blue800}{RGB}{24, 90, 188}
\definecolor{blue500}{RGB}{66, 133, 244}
\definecolor{blue400}{RGB}{102, 157, 246}
\definecolor{blue300}{RGB}{138, 180, 248}
\definecolor{blue200}{RGB}{174, 203, 250}
\definecolor{blue100}{RGB}{210, 227, 252}
\definecolor{blue50}{RGB}{232, 240, 254}

\crefname{figure}{Fig.}{Figs.}
\Crefname{figure}{Figure}{Figures}

\crefformat{equation}{(#2#1#3)}
\crefrangeformat{equation}{(#3#1#4)--(#5#2#6)}
\crefmultiformat{equation}{(#2#1#3)}{ and~(#2#1#3)}{, (#2#1#3)}{, and~(#2#1#3)}

\Crefformat{equation}{Equation~(#2#1#3)}
\Crefrangeformat{equation}{Equations~(#3#1#4)--(#5#2#6)}
\Crefmultiformat{equation}{Equations~(#2#1#3)}{ and~(#2#1#3)}{, (#2#1#3)}{, and~(#2#1#3)}

\begin{document}

\title{Neural Switch Optimization in Power Grids}

\author{
        Miha Zgubi\v{c}, 
        Eric Perim, 
        Kyri Baker, 
        Michael Klamkin,
        Christoffel Doorman, 
        Steven Bohez, 
        Yuan Chen,
        Azzeddine Chenine, 
        \c{C}a\u{g}lar \"Unl\"u,
        Sofia Liguori,
        Sophie Elster, 
        Sims Witherspoon, 
        Stijn Depla,
        R\'{e}mi Lam,
        Andreas Fidjeland, 
        Anna Koivuniemi, 
        Peter Battaglia,
        Marc Peter Deisenroth,
        Luis Piloto%
\thanks{All authors are with Google DeepMind, London, UK.}}

\maketitle


\renewcommand{\today}{2025-03-21}



\begin{abstract}
\input{sections/00_abstract}
\end{abstract}

\section{Introduction}
\input{sections/01_introduction}

\section{Problem Formulation}\label{sec:problem_formulation}
\input{sections/02_formulation}

\section{Neural Switch Optimization}
\input{sections/03_neural_optimisation}

\section{Baselines}\label{sec:baselines}
\input{sections/04_baselines}

\section{Dataset Generation}
\input{sections/05_dataset}

\section{Evaluation Metrics}
\input{sections/06_metrics}

\section{Results and Discussion}
\input{sections/07_results}

\section{Conclusion}
\input{sections/08_conclusions}

\appendix
\subsection{Model Configurations and Hyperparameters}\label{app:hyperparameters}
\input{sections/A2_hyperparameters}

\section*{Acknowledgments}
\input{sections/09_ack}

\bibliographystyle{IEEEtran}
\bibliography{main}

\end{document}

%% file: sections/00_abstract.tex
Transmission congestion management is a key process in ensuring reliable operation of power grids. The recent rise in associated costs to over \$17 billion in 2025 in the US alone renewed the urgency of finding alternative solutions. Non-costly topology optimization such as substation reconfiguration can reduce the need for costly redispatch and curtailment, but finding optimal switch configurations is a challenging mixed-integer nonlinear programming (MINLP) problem. Because solving the full MINLP problem is computationally demanding and impractically slow for large real-world power grids, operators typically resort to linear approximations of the AC power-flow equations. These approximations are less effective at reducing congestion and may result in infeasible solutions to the full nonlinear AC power-flow equations. We propose CANOS-Switch, a graph neural network model for predicting optimal switch configurations and compare it to baselines on 37-, 617-, and 2000-bus synthetic networks. We show that CANOS-Switch outperforms a DC-then-AC baseline on congestion reduction, solve time, and convergence rates, and is comparable to MINLP on congestion reduction, while being more than four orders of magnitude faster. This makes CANOS-Switch an alternative tool for congestion management with the potential to reduce the costs associated with redispatch actions.

%% file: sections/01_introduction.tex
Transmission congestion occurs when the power transferred from generators to consumers exceeds the thermal limits of the transmission lines. Globally, increases in electrical energy consumption and the challenges in building adequate transmission line capacity are pushing electrical grids to their operating limits~\cite{Marot22}. In addition to decreasing reliability, congestion leads to rapidly rising grid balancing costs, reaching approximately \$17 billion in 2025 in the US alone, an increase of more than 40\% from the previous year~\cite{gridstrategies2026congestion}.

Congestion management costs primarily arise from curtailment or redispatch, but non-costly measures such as dynamic line ratings, optimization of phase-shifting transformers, and topology reconfiguration can also reduce congestion \cite{MIRZAPOUR2024110304}. The more effective the non-costly actions are at reducing congestion, the fewer costly actions are required, resulting in a lower overall cost of ensuring reliable grid operation.

\begin{figure}[htbp]
    \centering
    \resizebox{\columnwidth}{!}{%
        \begin{tikzpicture}[
            node distance=1.5cm,
            circleNode/.style={circle, draw=black!60, line width=0.7pt, minimum size=0.45cm, inner sep=0pt},
            blueNode/.style={circleNode, fill=blue800},
            redNode/.style={circleNode, fill=blue200},
            greenNode/.style={circleNode, fill=blue500},
            small_dot/.style={circle, fill=black!60, draw=black!60, minimum size=4pt, inner sep=0pt},
            connection/.style={draw=black!60, line width=0.7pt}
        ]

            \node[blueNode] (N1) at (0, 1.8) {};
            \node[redNode] (N2) at (3.2, 1.8) {};
            
            \begin{scope}[shift={($(N1.north) + (-0.5, 0.3)$)}]
                \draw[connection] (-0.25, -0.1) -- (0.05, -0.1);
                \fill[draw=black!60, fill=blue800, line width=0.7pt] (-0.18, -0.1) rectangle (-0.02, 0.3);
                \node[anchor=base west, font=\small, inner sep=0pt] at (0.15, -0.1) {$, V_1, \theta_1$};
            \end{scope}

            \begin{scope}[shift={($(N2.north) + (-0.5, 0.3)$)}]
                \draw[connection] (-0.25, -0.1) -- (0.05, -0.1);
                \fill[draw=black!60, fill=blue200, line width=0.7pt] (-0.18, -0.1) rectangle (-0.02, -0.4);
                \node[anchor=base west, font=\small, inner sep=0pt] at (0.15, -0.1) {$, V_2, \theta_2$};
            \end{scope}

            \coordinate (S1_left) at ($(N1.east) + (1.0, 0)$);
            \coordinate (S1_right) at ($(N2.west) - (1.0, 0)$);
            
            \draw[connection] (N1.east) -- (S1_left);
            \draw[connection] (N2.west) -- (S1_right);
            
            \node[small_dot] (dot1) at (S1_left) {};
            \node[small_dot] (dot2) at (S1_right) {};
            
            \foreach \y in {-0.25, -0.08, 0.08, 0.25} {
                \draw[connection] (N1.west) -- ($(N1.west) + (-1.2, \y)$);
            }
            
            \foreach \y in {-0.25, -0.08, 0.08, 0.25} {
                \draw[connection] (N2.east) -- ($(N2.east) + (1.2, \y)$);
            }

            \node[greenNode] (N3) at (0, 0.6) {};
            \node[greenNode] (N4) at (3.2, 0.6) {};

            \coordinate (S2_left) at ($(N3.east) + (1.0, 0)$);
            \coordinate (S2_right) at ($(N4.west) - (1.0, 0)$);
            
            \draw[connection] (N3.east) -- (S2_left);
            \draw[connection] (N4.west) -- (S2_right);
            \draw[connection] (S2_left) -- (S2_right); 
            
            \node[small_dot] (dot3) at (S2_left) {};
            \node[small_dot] (dot4) at (S2_right) {};

            \foreach \y in {-0.25, -0.08, 0.08, 0.25} {
                \draw[connection] (N3.west) -- ($(N3.west) + (-1.2, \y)$);
            }
            
            \foreach \y in {-0.25, -0.08, 0.08, 0.25} {
                \draw[connection] (N4.east) -- ($(N4.east) + (1.2, \y)$);
            }

            \coordinate (LegendPos) at (1.6, -0.4);
            \begin{scope}[shift={($(LegendPos) + (-0.5, 0.5)$)}]
                \draw[connection] (-0.25, -0.1) -- (0.1, -0.1);
                \fill[draw=black!60, fill=blue500, line width=0.7pt] (-0.18, -0.1) rectangle (0.02, 0.05);
                \node[anchor=base west, font=\small, inner sep=0pt] at (0.2, -0.1) {$, V, \theta$};
            \end{scope}

        \end{tikzpicture}%
    }
    \vspace{-0.5cm}
    \caption{Diagram of a switch connecting two buses. The top panel shows the switch in an open state, where the left bus (dark blue circle) and the right bus (light blue circle) are electrically distinct, with their own voltages ($V_{1/2}, \theta_{1/2}$) and bus power balances (dark and light colored bars), arising from other connected components (thin lines on the side). The bottom panel shows the switch in the closed state, where the two buses share the same electric potential ($V, \theta$) and bus power balance.}
    \label{fig:network_switches}
\end{figure}
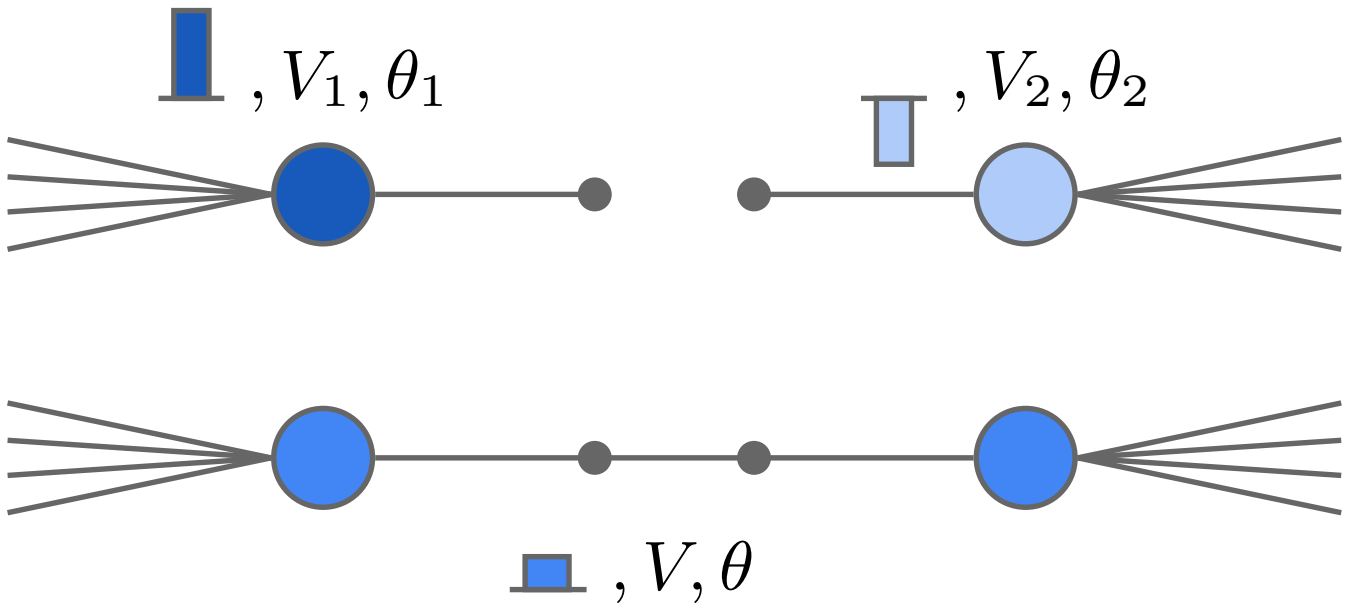

Topological changes include optimal transmission switching (OTS)~\cite{fisherOTS08, hedman08} and substation reconfiguration, which is typically executed via bus splitting and merging. Unlike in OTS, where the set of buses is fixed, bus splitting and merging dynamically changes the topology of the grid by opening and closing switches, as shown in \cref{fig:network_switches}.

The binary nature of switch states makes finding an optimal switch configuration a mixed-integer problem. Brute-force approaches are not suitable because the number of possible switch configurations grows exponentially with the number of switches and is intractable for realistically-sized networks. Mixed-integer nonlinear programming (MINLP) formulations capture the full complexity of the problem, but can be computationally prohibitive, potentially taking hours to obtain a single solution~\cite{BASTIANEL2026102182}. As a result, most previous work on switch state optimization has focused on simplifying the AC power-flow equations using linear or convex outer approximations and other relaxations to make the resulting optimization problem more tractable~\cite{MORSY2022108507, Zhou21, BASTIANEL2026102182, titz2026voltagesensitivedistributionfactorscontingency}.

The use of machine learning to obtain the solution to challenging, large-scale power system optimization problems can address the scalability issues with conventional optimization by shifting the computation from inference to training~\cite{piloto2024canosfastscalableneural, fioretto2020lagrangiandualityconstraineddeep}. However, previous work on using machine learning to optimize switch states or substation reconfiguration is relatively limited.

Graph neural networks (GNNs) have been used to learn when to perform topology reconfigurations via busbar splitting actions to reduce congestion, training over a linearized AC power-flow representation to screen candidate actions before solving a reduced mixed-integer programming (MIP) problem and restoring AC feasibility, taking $\approx 1$~minute on a 2000-bus network~\cite{rajaei2026transferablegraphlearningtransmission}. Other applications include increasing network flows between zones~\cite{Meng2025FlowAwareGF} by learning the optimal binary state of switches, but also use a DC power-flow representation.

Here, we train CANOS-Switch, a two-stage GNN to learn solutions to the full MINLP representing a congestion management optimization problem with AC power flow constraints. CANOS-Switch provides empirically close-to-optimal switch states within fractions of a second verified on synthetic networks with up to 2000 buses. Our contributions are as follows:

\begin{itemize}
    \item We train an unsupervised CANOS-Switch model that learns to predict switch states without seeing any labeled examples. The congestion reduction is comparable to the DC-then-AC baseline.
    \item We train a semi-supervised CANOS-Switch model that learns from high-quality labeled switch states. It consistently outperforms both the unsupervised model and the DC-then-AC baseline in congestion reduction, at the cost of having to acquire training labels.
    \item Both model variants have significantly faster inference times than the baselines. We show that average inference times are three orders of magnitude faster than traditional mixed integer linear programming (MILP) solvers, and four orders of magnitude faster than MINLP solvers, with the advantage growing with network size.
\end{itemize}

%% file: sections/02_formulation.tex
We consider a congestion management problem with fixed active power dispatch (with the exception of the slack generator) using non-costly switch status changes, reactive power generation, and complex voltages as decision variables~\cite{pop_pst}. Our objective minimizes the total thermal overload across all branches
\begin{equation} \label{eq:objective}
    \min \sum_{(i,j) \in \mathcal{E}} \alpha_{ij},
\end{equation}
where $\alpha_{ij}$ is the apparent power flow exceeding the rating (in per-unit) on a branch $ij$, and $\mathcal{E}$ is the set of all branches.

\subsection{Switches and Equipotential Subgraphs}

Switches connect two buses with infinite admittance when closed and zero admittance when open. Effectively, they short-circuit their terminal buses, merging them into one and enabling dynamic topology optimization. As a result, they introduce a constraint on the voltage angles and magnitudes of the two connected buses, so that
\begin{equation} \label{eq:voltages_over_switches}
\left.
\begin{aligned}
    V_i &= V_j \\
    \theta_i &= \theta_j
\end{aligned}
\right\} \quad \text{if } s_{ij} = 1 \quad \forall (i,j) \in \mathcal{S},
\end{equation}
where $V_i$ and $\theta_i$ are the voltage magnitude and angle at bus $i$, $s_{ij} \in \{0, 1\}$ is the binary status variable for a switch connecting buses $i$ and $j$, and $\mathcal{S}$ is the set of all switches.

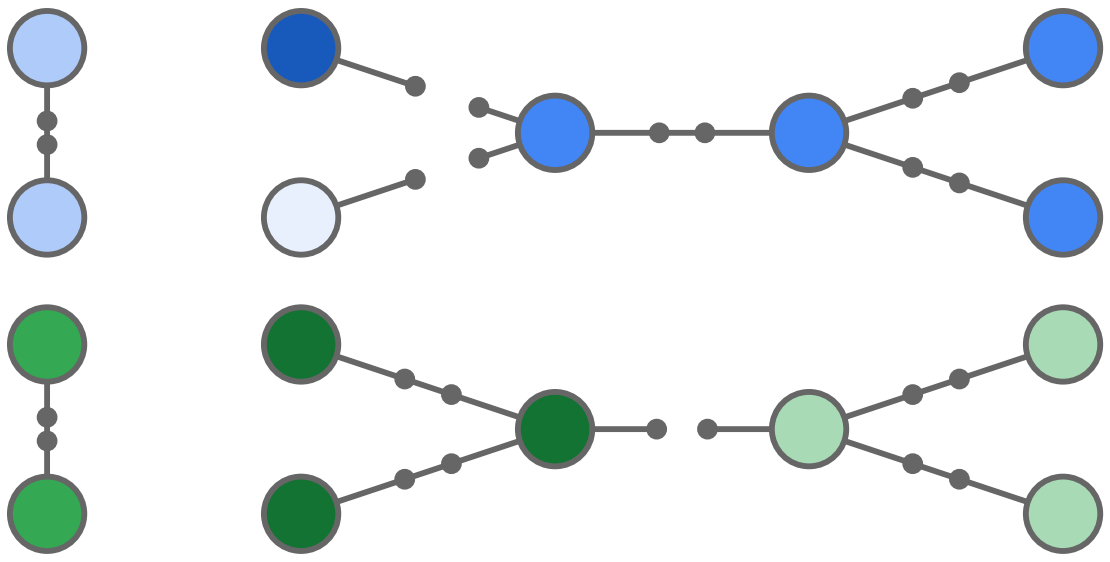
\begin{figure}[htbp]
  \centering
  \begin{tikzpicture}[
    scale=0.70, 
    every node/.style={transform shape},
    large_node/.style={circle, draw=black!60, line width=1.1pt, minimum size=20pt, inner sep=0pt},
    small_dot/.style={circle, fill=black!60, draw=black!60, minimum size=4pt, inner sep=0pt},
    connection/.style={draw=black!60, line width=1.1pt}
  ]

    \node[large_node, fill=blue200] (A0) at (-2.4, 2.2) {};
    \node[large_node, fill=blue200] (B0) at (-2.4, 0.6) {}; 
    
    \node[large_node, fill=blue800] (A) at (0, 2.2) {};
    \node[large_node, fill=blue50] (B) at (0, 0.6) {};
    \node[large_node, fill=blue500] (C) at (2.4, 1.4) {};
    \node[large_node, fill=blue500] (D) at (4.8, 1.4) {};
    \node[large_node, fill=blue500] (E) at (7.2, 2.2) {};
    \node[large_node, fill=blue500] (F) at (7.2, 0.6) {};

    \draw[connection] (A0) -- (B0)
      node[small_dot, pos=0.37] {} 
      node[small_dot, pos=0.63] {};

    \draw[connection] (A) -- ($(A)!0.45!(C)$) node[small_dot] {};
    \draw[connection] (B) -- ($(B)!0.45!(C)$) node[small_dot] {};
    \draw[connection] (C) -- ($(C)!0.3!(A)$) node[small_dot] {};
    \draw[connection] (C) -- ($(C)!0.3!(B)$) node[small_dot] {};

    \draw[connection] (C) -- (D) 
      node[small_dot, pos=0.37] {} 
      node[small_dot, pos=0.63] {};

    \draw[connection] (D) -- (E) 
      node[small_dot, pos=0.37] {} 
      node[small_dot, pos=0.63] {};
    \draw[connection] (D) -- (F) 
      node[small_dot, pos=0.37] {} 
      node[small_dot, pos=0.63] {};

    \node[large_node, fill=green500] (G0) at (-2.4, -0.6) {};
    \node[large_node, fill=green500] (H0) at (-2.4, -2.2) {}; 

    \node[large_node, fill=green800] (G) at (0, -0.6) {};
    \node[large_node, fill=green800] (H) at (0, -2.2) {};
    \node[large_node, fill=green800] (I) at (2.4, -1.4) {};
    \node[large_node, fill=green200] (J) at (4.8, -1.4) {};
    \node[large_node, fill=green200] (K) at (7.2, -0.6) {};
    \node[large_node, fill=green200] (L) at (7.2, -2.2) {};

    \draw[connection] (G0) -- (H0)
      node[small_dot, pos=0.37] {} 
      node[small_dot, pos=0.63] {};

    \draw[connection] (G) -- (I) 
      node[small_dot, pos=0.37] {} 
      node[small_dot, pos=0.63] {};
    \draw[connection] (H) -- (I) 
      node[small_dot, pos=0.37] {} 
      node[small_dot, pos=0.63] {};

    \draw[connection] (I) -- ($(I)!0.4!(J)$) node[small_dot] {};
    \draw[connection] (J) -- ($(J)!0.4!(I)$) node[small_dot] {};

    \draw[connection] (J) -- (K) 
      node[small_dot, pos=0.37] {} 
      node[small_dot, pos=0.63] {};
    \draw[connection] (J) -- (L) 
      node[small_dot, pos=0.37] {} 
      node[small_dot, pos=0.63] {};

  \end{tikzpicture}
  \caption{Switch states define the number of equipotential subgraphs and their bus composition. Buses in the same equipotential subgraph are shown in the same color to represent their equal voltages and shared bus power balance.}
  \label{fig:equipotential}
\end{figure}

Any two buses connected by a path of closed switches are consequently at the same electric potential. Thus, closed switches partition the graph into \textit{equipotential subgraphs}, disjoint sets of one or more buses constrained to the same voltage.  This is shown in \cref{fig:equipotential}.

We can therefore rewrite \cref{eq:voltages_over_switches} as
\begin{equation} \label{eq:voltages_over_subgraphs}
\left.
\begin{aligned}
    V_i &= V_{\gamma} \\
    \theta_i &= \theta_{\gamma}
\end{aligned}
\right\} \quad \forall i \in \gamma \quad \forall \gamma \in \Gamma,
\end{equation}
where $V_{\gamma}$ and $\theta_{\gamma}$ are the voltage magnitude and angle on the equipotential subgraph $\gamma$, and $\Gamma$ is the set of equipotential subgraphs.

Note that the number of equipotential subgraphs and their bus membership depend on the values of $s_{ij}$, and that lines and transformers are irrelevant for the equipotential subgraphs.

\subsection{Equipment and Physical Constraints}

In addition to constraints introduced by switches, voltage magnitudes must obey bounds
\begin{align}
    & V_i^{\min} \le V_i \le V_i^{\max} \quad \forall i \in \mathcal{N}, \label{eq:v_lim} 
\end{align}
and, at generator buses, satisfy generator voltage bounds
\begin{align}
    & V_g^{\min} \le V_i \le V_g^{\max} \quad \forall g \in \mathcal{G}_i, \; \forall i \in \mathcal{N}, \label{eq:v_set}
\end{align}
where $V_i^{\min/\max}$ ($V_g^{\min/\max}$) are the voltage bounds at bus ${i}$ (generator $g$), $\mathcal{N}$ is the set of all buses, and $\mathcal{G}_i$ is the set of generators at bus $i$. The voltage angle at the reference bus is set to zero: $\theta_{\text{ref}} = 0$. Solutions must additionally satisfy real and reactive power bounds at generators 
\begin{align}
    & P_{g_s}^{\min} \le P_{g_s} \le P_{g_s}^{\max}, ~ \quad \forall g_s \in \mathcal{G}_s \label{eq:p_slack_lim} \\
    &P_g = P_g^{\text{set}}, ~ \quad \forall g \in \mathcal{G} \backslash \mathcal{G}_s\\
    & Q_{g}^{\min} \le Q_{g} \le Q_{g}^{\max}, ~ \quad \forall g \in \mathcal{G} \label{eq:q_gen_lim} 
\end{align}
where $\mathcal{G}_s$ is the set of slack generators, which are assumed to have flexible power output with very large $P_{g_s}^{\max}$, $\mathcal{G}$ is the set of all generators, $\mathcal{G} \backslash \mathcal{G}_s$ is the set of all non-slack generators with active power output each fixed to $P_g^{\text{set}}$, and $P_{g}^{\min / \max}$ ($Q_{g}^{\min / \max}$) are the real (reactive) lower and upper bounds at generator $g$.

The solutions must also satisfy the AC branch power flow equations
\begin{align}
    & P_{ij} = t^2_{ij} V_i^2 (g_{ij} + g_{sh,ij}) - t_{ij} V_i V_j \big(g_{ij} \cos(\theta_i - \theta_j - \phi_{ij}) \big.\nonumber \\
    & \big.\qquad + b_{ij} \sin(\theta_i - \theta_j - \phi_{ij})\big) \quad \forall (i,j) \in \mathcal{E} \label{eq:pf_p} \\
    & Q_{ij} = -t^2_{ij} V_i^2 (b_{ij} + b_{sh,ij}) - t_{ij} V_i V_j \big(g_{ij} \sin(\theta_i - \theta_j - \phi_{ij})\big. \nonumber \\
    & \big.\qquad - b_{ij} \cos(\theta_i - \theta_j - \phi_{ij})\big) \quad \forall (i,j) \in \mathcal{E}, \label{eq:pf_q}
\end{align}
where $P_{ij}$ and $Q_{ij}$ are the active and reactive power flows on branches, $t_{ij}$ is the tap magnitude on the transformer (one in the case of AC lines), and $\phi_{ij}$ is the voltage phase shift introduced by a transformer (zero in the case of AC lines) between buses $i$ and $j$. Parameters $g_{ij}$ and $b_{ij}$ are the series conductance and susceptance of the branch connecting buses $i$ and $j$, and $g_{sh,ij}$ and $b_{sh,ij}$ are the shunt conductance and susceptance on branch $ij$, respectively.

Bounds on apparent power flows across each branch $(i,j) \in \mathcal{E}$ connecting buses $i$ and $j$ are given as
\begin{equation}
\begin{aligned}
    P_{ij}^2 + Q_{ij}^2 &\le (S_{ij}^{\max} + \alpha_{ij})^2
    \label{eq:thermal}
\end{aligned}
\end{equation}
where, as mentioned above, $\alpha_{ij}$ is the apparent power flow exceeding the rating (in per-unit) on branch $(i,j)$.

Finally, the bus power balance equations are modified from their usual form by summing over the equipotential subgraphs instead of individual buses, which reflects that buses connected via closed switches are short-circuited and behave as a single bus. We require the power balance violations at each subgraph to be zero, i.e.,
\begin{align}
    & \Delta^p_{\gamma} = 0 \\
    & \Delta^q_{\gamma} = 0
\end{align}
for $\gamma \in \Gamma$, where we define the power balance violations as
\begin{align}
    & \Delta^p_{\gamma} = \sum_{g \in \mathcal{G}_{\gamma}} P_g - \sum_{d \in \mathcal{D}_{\gamma}} P_{d} - \sum_{i \in \gamma} G_{sh,i} V_i^2 - \sum_{i \in \gamma} \sum_{j \in \Omega_i} P_{ij}, \label{eq:pb_p} \\
    & \Delta^q_{\gamma} = \sum_{g \in \mathcal{G}_{\gamma}} Q_{g} - \sum_{d \in \mathcal{D}_{\gamma}} Q_{d} + \sum_{i \in \gamma} B_{sh,i} V_i^2 - \sum_{i \in \gamma} \sum_{j \in \Omega_i} Q_{ij}. \label{eq:pb_q}
\end{align}
Here $\mathcal{G}_{\gamma}$ is the set of all generators connected to buses in $\gamma$, $\mathcal{D}_{\gamma}$ is the set of all loads connected to buses in $\gamma$, $\Omega_i$ is the set of all neighboring buses connected to bus $i$ via lines and transformers, $P_g$ ($Q_g$) denotes real (reactive) generation, and $P_d$ ($Q_d$) denotes real (reactive) demand.

\subsection{Decision Variables}

In addition to the binary \emph{switch decision variables} $s_{ij} \in \{0, 1\}$, $\forall (i,j) \in \mathcal{S}$, the solution decides a set of continuous \emph{state decision variables}: $\{V_i, \theta_i, Q_g, P_{g_s}\}$, $\forall i \in \mathcal{N}$, $\forall g \in \mathcal{G}$, $\forall g_s \in \mathcal{G}_s$.

%% file: sections/03_neural_optimisation.tex
In classical power grid optimization, switches are usually modeled in one of three ways:
\begin{itemize}
    \item Near-zero impedance lines: Switches have zero impedance, which results in ill-conditioned admittance matrices. A near-zero value is used instead, leading to approximate results.
    \item Merging buses: An exact approach, but each switch decision changes the topology of the network.
    \item Additional and modified constraints~\cite{monticelli1991modeling}: Closed switches couple the voltages of connected buses. They also allow the power to flow across them, which needs to be accounted for in the power balance constraint.
\end{itemize}

To avoid numerical issues with ill-conditioned admittance matrices and to circumvent modeling topology changes explicitly, we choose the approach of adding and modifying constraints. In our model, we enforce, by construction, identical voltages on the buses in an equipotential subgraph at inference time. Kirchhoff's power balance law is satisfied by balancing injections and withdrawals at the equipotential subgraph level.

We describe and compare models using two learning approaches: fully unsupervised, where both the switch decision variables and the state decision variables are learned without labels, and a semi-supervised approach, where switch decisions are learned from a reference baseline in a supervised way, and the state variables are learned in an unsupervised way.

Semi-supervised learning has two important limitations: it requires labeled data, which may be computationally costly to generate, and its performance is upper-bounded by the quality of the labeled data. 

Unsupervised learning circumvents these limitations but requires an end-to-end differentiable architecture. In this paradigm, the loss function is composed directly of the optimization objective and constraint violations, providing the gradient signal necessary to steer the model toward feasible and optimal solutions. Note that this requires propagating gradients not just \emph{in the presence} of a changing graph topology, but \emph{with respect to} the variables that modify the topology.

This is the central challenge addressed in this paper: the learned model decisions for switch status modify the topology of the network. This dependency introduces two specific implementation imperatives:
\begin{enumerate}
    \item The architecture must enforce identical bus voltage magnitude and angle across buses in the same equipotential subgraph.
    \item The power balance must be satisfied over equipotential subgraphs.
\end{enumerate}

The first issue is solved using the equipotential projection layer. The model produces a latent voltage for each bus, followed by a layer that averages the voltages across the equipotential subgraphs.

There are two solutions to the second issue: (i) computing the power balance per bus, followed by summing the balances across the equipotential subgraphs, and (ii) explicit modeling of switch flows using an approximate iterative algorithm.

Finally, note that the unsupervised learning approach requires all operations to be differentiable. Specifically, gradients must flow through discrete decisions for switch status. This is solved by using a tempered straight-through estimator (STE)~\cite{bengio2013estimatingpropagatinggradientsstochastic, liu2023bridgingdiscretebackpropagationstraightthrough}.

\subsection{Model Architecture}

We introduce CANOS-Switch, a two-stage encode-process-decode heterogeneous graph neural network loosely based on CANOS in~\cite{piloto2024canosfastscalableneural}. To admit fully unsupervised topology optimization, the most important refinements from CANOS are the unsupervised nature of training, the two-stage nature of the model, the additional layers handling binary switch decision variables, and a differentiable power-flow layer.

\begin{figure}[!t]
    \centering
    \resizebox{0.4\columnwidth}{!}{%
        \begin{tikzpicture}[
            font=\rmfamily\small, 
            node distance=0.3cm and 1.5cm,
            boxbase/.style={
                draw=black!70,
                line width=0.8pt,
                rounded corners=5pt,
                text centered,
                inner sep=0pt,
                text width=4.3cm, 
                minimum height=0.5cm
            },
            gnn/.style={boxbase, fill=yellow400, text=black},
            binar/.style={boxbase, fill=binargray, text=black},
            proj/.style={boxbase, fill=blue400, text=black},
            feas/.style={boxbase, fill=blue400, text=black},
            flow/.style={boxbase, fill=green400, text=black},
            loss/.style={boxbase, fill=white, draw=black!60, text=black, minimum height=0.65cm, rounded corners=8pt},
            conn/.style={draw=black!50, line width=1.0pt},
            arrow/.style={draw=black!50, line width=1.0pt, -{Stealth[scale=1.0]}}
        ]
            \node[gnn] (gnn1A) {Switch GNN};
            
            \node[binar, below=of gnn1A] (binarA) {Binarization};
            \node[gnn, below=of binarA] (gnn2A) {State GNN};
            \node[proj, below=of gnn2A] (projA) {Equipotential projection};
            \node[feas, below=of projA] (feasA) {Voltage feasibility};
            \node[flow, below=of feasA] (flowA) {Power-flow};
            \node[loss, below=0.5cm of flowA] (lossA) {Solution}; 
        
            \path[conn] (gnn1A) -- (binarA);
            \path[conn] (binarA) -- (gnn2A);
            \path[conn] (gnn2A) -- (projA);
            \path[conn] (projA) -- (feasA);
            \path[conn] (feasA) -- (flowA);
            \path[arrow] (flowA) -- (lossA);


        \end{tikzpicture}%
    }
    \vspace{-0.2cm}
    \caption{Inference is shared by both CANOS-Switch model variants. Switch GNN outputs logits, which are binarized and fed into the State GNN. This is followed by three parameter-free layers: the equipotential projection layer, the voltage feasibility layer, and the power-flow layer.}
    \label{fig:model}
\end{figure}
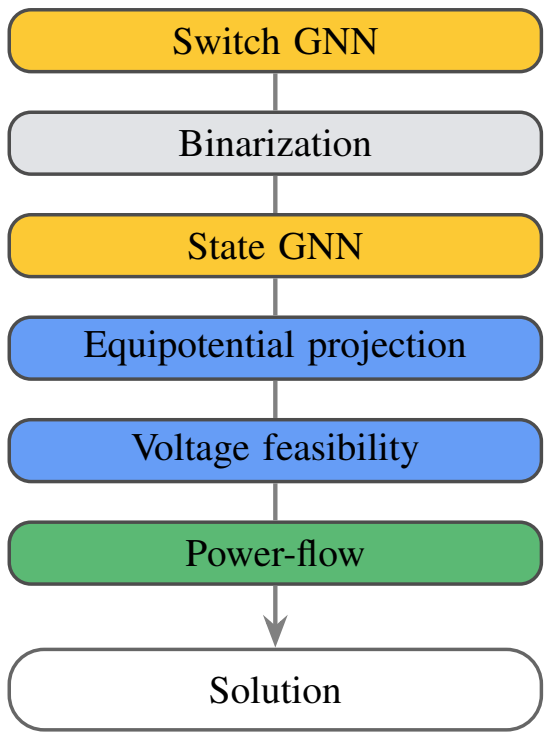

\begin{figure}[t]
    \centering
    \resizebox{\columnwidth}{!}{%
        \begin{tikzpicture}[
            font=\rmfamily\small, 
            node distance=0.3cm and 1.0cm,
            boxbase/.style={
                draw=black!70,
                line width=0.8pt,
                rounded corners=5pt,
                text centered,
                inner sep=0pt,
                text width=3.cm, 
                minimum height=0.5cm
            },
            gnn/.style={boxbase, fill=yellow400, text=black},
            binar/.style={boxbase, fill=binargray, text=black},
            feas/.style={boxbase, fill=blue400, text=black},
            flow/.style={boxbase, fill=green400, text=black},
            loss/.style={boxbase, fill=white, draw=black!60, text=black, minimum height=0.65cm, rounded corners=8pt},
            conn/.style={draw=black!50, line width=1.0pt},
            arrow/.style={draw=black!50, line width=1.0pt, -{Stealth[scale=1.0]}},
            gradarrow/.style={draw=red!70, line width=1.2pt, dashed, -{Stealth[scale=1.0]}},
            graddot/.style={draw=red!70, line width=1.2pt, dashed},
            stopmark/.style={draw=red!80, fill=red!10, line width=1.2pt, minimum size=0.25cm, inner sep=0pt, cross out}
        ]
            \node[gnn] (gnn1A) {Switch GNN};
            \node[binar, below=of gnn1A] (binarA) {Binarization};
            \node[gnn, below=of binarA] (gnn2A) {State GNN};
            \node[feas, below=of gnn2A] (feasA) {Voltage feasibility};
            \node[loss, below=0.8cm of feasA] (lossA) {$\mathcal{L}_\text{th} + \mathcal{L}_\text{v} + \mathcal{L}_\text{pb}$}; 
            
            \node[above=0.2cm of gnn1A, align=center] {Unsupervised \\ Initial training \\ (first $n_{\text{initial}}$ steps)};

            \path[arrow] (binarA) -- (gnn1A);
            \path[arrow] (gnn2A) -- (binarA);
            \path[arrow] (feasA) -- (gnn2A);
            \path[arrow] (lossA) -- (feasA);
            
            \path[arrow] (lossA.west) -- ++(-0.3,0) |- node[pos=0.5, above] {$\times \gamma_{\text{pb}}$} (binarA.west);

            \node[gnn, right=0.5cm of gnn1A] (gnn1B) {Switch GNN};
            \node[binar, below=of gnn1B] (binarB) {Binarization};
            \node[gnn, below=of binarB] (gnn2B) {State GNN};
            \node[feas, below=of gnn2B] (feasB) {Voltage feasibility};
            \node[loss, below=0.8cm of feasB] (lossB) {$\mathcal{L}_\text{th} + \mathcal{L}_\text{v} + \mathcal{L}_\text{pb}$}; 
            
            \node[loss, below=0.4cm of lossB] (suplossB) {$\mathcal{L}_{\text{supervised}}$};

            \node[above=0.2cm of gnn1B, align=center] {Semi-supervised \\ Initial training \\ (first $n_{\text{initial}}$ steps)};

            \path[arrow] (binarB) -- (gnn1B);
            \path[arrow] (feasB) -- (gnn2B);
            \path[arrow] (lossB) -- (feasB);

            \path[arrow] (suplossB.west) -- ++(-0.3,0) |- (binarB.west);

            \node[gnn, right=0.3cm of gnn1B] (gnn1C) {Switch GNN};
            \node[binar, below=of gnn1C] (binarC) {Binarization};
            \node[gnn, below=of binarC] (gnn2C) {State GNN};
            \node[feas, below=of gnn2C] (feasC) {Voltage feasibility};
            \node[flow, below=of feasC] (flowC) {Power-flow};
            \node[loss, below=0.8cm of flowC] (lossC) {$\mathcal{L}_\text{th} + \mathcal{L}_\text{v} + \mathcal{L}_\text{pfr} + \mathcal{L}_\text{vb}$}; 

            \node[above=0.2cm of gnn1C, align=center] {Both \\ Fine-tuning \\ (last $n_{\text{fine-tune}}$ steps)};

            \path[arrow] (feasC) -- (gnn2C);
            \path[arrow] (flowC) -- (feasC);
            \path[arrow] (lossC) -- (flowC);
            
        \end{tikzpicture}%
    }
    \vspace{-0.3cm}
    \caption{Gradient propagation for the unsupervised and semi-supervised CANOS-Switch models. Left: initial training of the unsupervised variant during the first $n_\text{initial}$ training steps. Gradients propagate to Switch GNN via the direct path, dampened by $\gamma_\text{pb}$, and via the indirect path through the voltage feasibility layer. No power-flow layer is present. Middle: initial training of the semi-supervised variant during the first $n_\text{initial}$ training steps. Only the gradients from $\mathcal{L}_{\text{supervised}}$ affect Switch GNN, and only gradients from the unsupervised losses affect State GNN. No power-flow layer is present. Right: fine-tuning is done by both variants during the last $n_\text{fine-tune}$ training steps. The power-flow layer is included, and gradients stop at State GNN and do not affect Switch GNN.}
    \label{fig:training_model}
\end{figure}
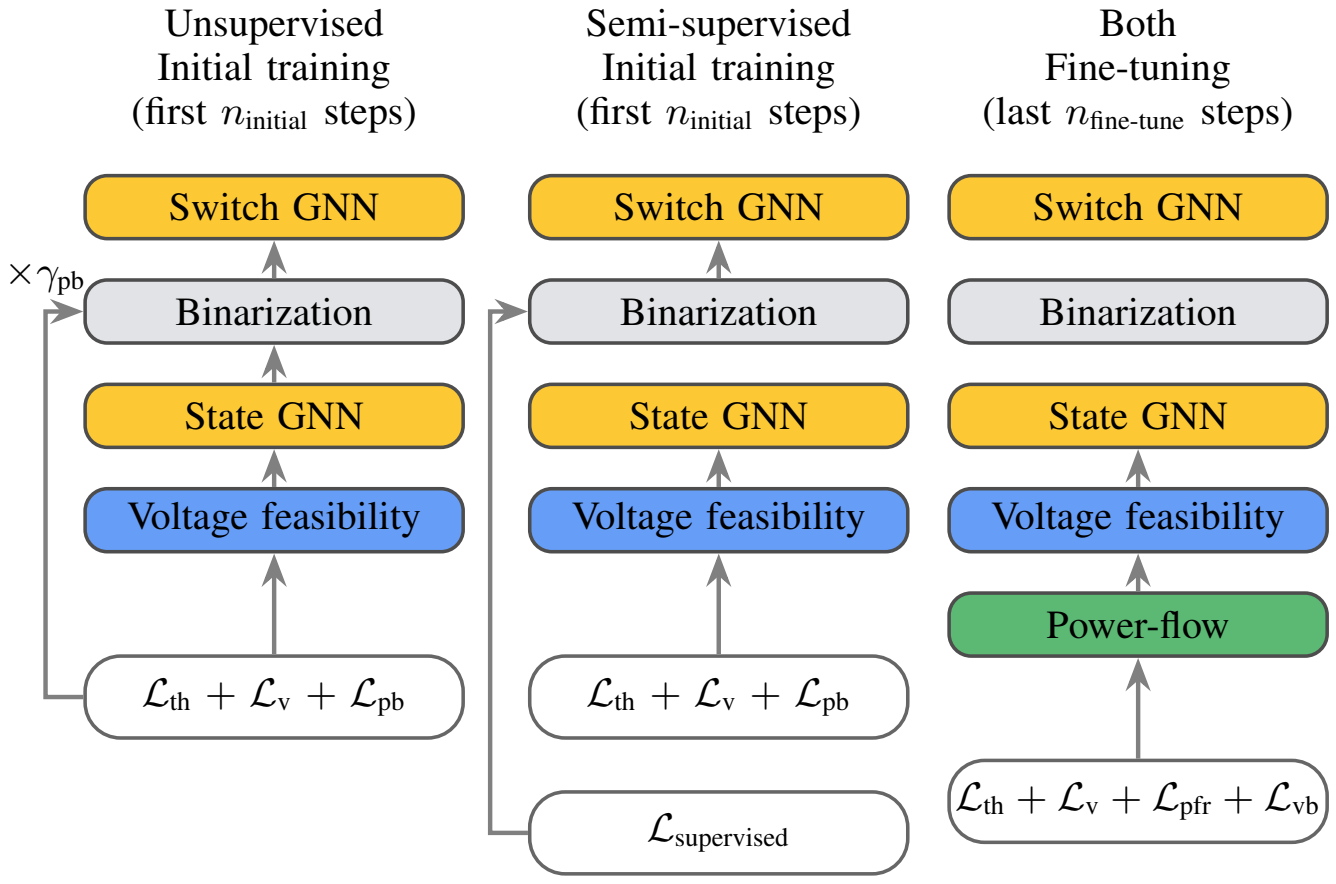

\cref{fig:model} shows the diagram of the CANOS-Switch model inference. Note that the variants share the same inference structure, but differ in the forward and backward passes during training, shown in \cref{fig:training_model}.

Inference consists of two GNN blocks, followed by three specialized parameter-free layers. Switch GNN outputs switch decision logits which are binarized by taking the $\arg\!\max$. State GNN is conditioned on the binary switch decisions and outputs the state decision variables. To ensure satisfaction of voltage constraints across switch-connected buses, the novel equipotential projection layer is applied after the State GNN, followed by a voltage feasibility layer. Finally, a differentiable AC power-flow layer ensures exact satisfaction of bus power balance constraints over equipotential subgraphs.

Each GNN is an encode-process-decode model. The encoder is a dense layer followed by layer norm for each network node or edge type that maps all features to a vector of hidden size $h$. Each process step comprises $n_\text{mp}$ message passing steps, implemented as interaction networks~\cite{battaglia2016interactionnetworkslearningobjects} with independent learning parameters. Each multi-layer perceptron (MLP) in the interaction network has $l$ layers and hidden size $h$ shared with the encoder, and is followed by a layer norm. The decoder has $l_d$ layers of hidden size $h_d$, followed by a layer norm and an additional output layer. Values are shown in \cref{app:hyperparameters}.

Model training, shown in~\cref{fig:training_model}, skips the equipotential projection layer and consists of initial training for $n_\text{initial}$ steps, followed by $n_\text{fine-tune}$ fine-tuning steps. Initial training skips the power-flow layer and trains both GNNs. During fine-tuning the Switch GNN weights are frozen and the power-flow layer is used to obtain a more accurate signal for tuning State GNN weights.

We used the schedule-free~\cite{defazio2024roadscheduled} variant of AdamW~\cite{loshchilov2019decoupledweightdecayregularization} with tuned weight decay. To stabilize unsupervised learning of switch states we also include an optional custom tanh-rms normalization of switch state gradients, $g_i \to \tanh\!\big(\frac{g_i}{\mathrm{RMS}(g) + \epsilon}\big)$, which is akin to a localized smooth gradient clipping. All hyperparameters for the architecture and for training are detailed in \cref{app:hyperparameters}.

\subsection{Equipotential Projection Layer}
\label{sec:voltage_projection}

The equipotential projection layer ensures voltage equality over buses in the same equipotential subgraph. To do that, we first compute subgraph labels, a representation of the equipotential subgraphs. Note that subgraph labels need to be recomputed for each switch state configuration.

Subgraph labels are a vector of length $|\mathcal{N}|$, where each bus is assigned a label that represents the equipotential subgraph it belongs to. The labels are computed via the minimum label propagation algorithm. The algorithm initializes each bus with a unique label, followed by iterations of minimum label propagation. During each iteration, \emph{closed} switches facilitate message-passing by adopting the minimum label of their incident buses. These labels are then aggregated at the bus level using a $\min$-reduction over attached closed switches. The iteration stops when labels are unchanged after an iteration.

The encode-process-decode model outputs a latent voltage magnitude ($\tilde{V}_i$) and angle ($\tilde{\theta}_i$) for each bus in the network. The equipotential projection layer computes the latent equipotential voltage magnitude and angle as the averages over the subgraph
\begin{align}
    & \tilde{V}_{\gamma} = \frac{1}{|\gamma|}\sum_{i \in \gamma} \tilde{V}_i, \\
    & \tilde{\theta}_{\gamma} = \frac{1}{|\gamma|}\sum_{i \in \gamma} \tilde{\theta}_i.
\end{align}
The subgraph voltage bounds are computed as the minimum upper bound and maximum lower bound of the individual bounds in the equipotential subgraph,
\begin{align}
    & V^{\max}_{\gamma} = \min_{i \in \gamma} V_i^{\max}, \\
    & V^{\min}_{\gamma} = \max_{i \in \gamma} V_i^{\min}.
\end{align}
The bus types are merged over the equipotential subgraph with the following priority order: reference bus, PV bus, PQ bus.

\subsection{Voltage Feasibility Layer}

The voltage feasibility layer pins the voltage angle to zero on the subgraph containing the reference bus, while preserving the projected latent angle elsewhere. It maps the latent voltage magnitude to the feasible range via a sigmoid:
\begin{align}
    & \theta_{\gamma} = \begin{cases} 0 & \text{if } \text{ref} \in \gamma, \\ \tilde{\theta}_{\gamma} & \text{otherwise,} \end{cases} \\
    & V_{\gamma} = V_{\gamma}^{\min} + (V_{\gamma}^{\max} - V_{\gamma}^{\min}) \operatorname{sigmoid}(\tilde{V}_{\gamma}).
\end{align}

\subsection{Differentiable Power-Flow Layer}

The differentiable power-flow layer~\cite{DC3, deepopf, pop_pst} serves a dual purpose: it ensures the satisfaction of the bus power balance constraint (\cref{eq:pb_p,eq:pb_q}) in the forward pass, and propagates gradients consistent with the physics of power flows via implicit differentiation in the backward pass. The layer iterates Newton--Raphson steps until convergence, and enforces reactive power bound constraints (\cref{eq:q_gen_lim}) via PV/PQ bus type switching. Because this process holds voltage magnitudes fixed only at reference and active PV subgraphs, while solving freely for voltage magnitudes at PQ subgraphs, solved post-power-flow voltages can move outside $[V_{\gamma}^{\min}, V_{\gamma}^{\max}]$ for PQ subgraphs; these residual violations are minimized via training penalties (\cref{sec:loss_functions}). If the procedure fails to converge in training, the layer acts as an identity function.

To increase throughput in the presence of varying switch states, we use a Jacobian formulation that enables a single symbolic factorization independent of switch states. This factorization can be pre-computed ahead of time, avoiding expensive analysis of the Jacobian for each solve. Indeed, a common way to model switches in power flow is by contraction: merging buses connected by closed switches before forming the admittance matrix. However, since different switch decisions produce different topologies after contraction, this requires pre-computing separate factorizations for each potentially realized topology. This quickly becomes impractical as the number of switches grows. 

Instead, we dynamically reassign rows of the system at runtime. We first detect the equipotential subgraphs formed by the switches and for each subgraph choose a representative bus. Then, the representative's Jacobian rows model power balance for the entire subgraph, while the rows of non-representative buses are replaced by voltage-equality constraints coupling to the representative. This shifts the responsibility of satisfying equipotential constraints from the contraction step to the power-flow solver. We pre-compute the indices of all possible non-zeros under these rules to form a union pattern. Although this approach trades off Jacobian sparsity for the ability to share the symbolic factorization, in practice switches only link relatively small subgraphs, keeping the overhead minimal.

\subsection{Loss Functions}
\label{sec:loss_functions}

The unsupervised loss function comprises five terms
representing the thermal overloads ($\mathcal{L}_{\text{th}}$), the violation of voltage equality over switches ($\mathcal{L}_{\text{v}}$), the bus power balance ($\mathcal{L}_{\text{pb}}$), a power-flow regression loss ($\mathcal{L}_{\text{pfr}}$), and a post-power-flow voltage-bound penalty ($\mathcal{L}_{\text{vb}}$), defined as:
\begin{align}
    & \mathcal{L}_{\text{th}} =  \frac{w_{\text{th}}}{|\mathcal{E}|} \sum_{(i,j) \in \mathcal{E}} f_\text{vp}(\alpha_{ij}), \\
    & \mathcal{L}_{\text{v}} = \sum_{(i,j) \in \mathcal{S}} f_\text{vp}\big(s_{ij}(|V_i - V_j| + |\theta_i - \theta_j|)\big), \\
    & \mathcal{L}_{\text{pb}} = \lambda_{\text{pb}} \sum_{i \in \mathcal{N}} \big( f_\text{vp}(|\Delta^p_i|) + f_\text{vp}(|\Delta^q_i|) \big), \\
    & \mathcal{L}_{\text{pfr}} = \lambda_{\text{pfr}} \big(\operatorname{MSE}(\hat{V}) + \operatorname{MSE}(\hat{\theta}) + \operatorname{MSE}(\hat{P}_g) + \operatorname{MSE}(\hat{Q}_g)\big), \\
    & \mathcal{L}_\text{vb} = \lambda_{\text{vb}} \left(\frac{1}{|\mathcal{N}|}\sum_{i \in \mathcal{N}} \big((1 + v_i)^{p_{\text{pen}}} - 1\big)^{p_{\text{agg}}}\right)^{1/p_{\text{agg}}}, \label{eq:vb_loss}
\end{align}
where $f_\text{vp}$ is the violation penalty function, $\Delta^p_i$ and $\Delta^q_i$ are the per-bus active and reactive power imbalances (\cref{alg:switch_flow}), $\lambda_{\text{pb}}$ is fixed to $10^6$, $\lambda_\text{pfr}$ decays linearly from $\lambda^{\text{init}}_\text{pfr}$ to $\lambda^{\text{end}}_\text{pfr}$ over $n_{\lambda_\text{pfr}}$ training steps, $\operatorname{MSE}(\hat{\cdot})$ is the mean squared error between the pre-power-flow layer predictions ($\hat{\cdot}$) and respective post-power-flow values across buses or generators, and $v_i = \max(0,\, V_i - V_i^{\max},\, V_i^{\min} - V_i)$ is the voltage bound violation on bus $i$.

During initial training only $\mathcal{L}_{\text{th}}$, $\mathcal{L}_{\text{v}}$, and $\mathcal{L}_{\text{pb}}$ are used because the power-flow layer is not active, which makes $\mathcal{L}_{\text{pfr}}$ undefined and $\mathcal{L}_\text{vb}$ zero by construction.

During fine-tuning, the power-flow layer is enabled. As a result $\mathcal{L}_{\text{pb}} = 0$ for converged instances. $\mathcal{L}_{\text{vb}}$ is used to penalize the post-power-flow bus voltage bound violations.

Following~\cite{pop_pst}, $\mathcal{L}_{\text{vb}}$ applies a shifted power penalty with exponent $p_{\text{pen}}$ and power mean aggregation with exponent $p_{\text{agg}}$ to emphasize worst-case buses, with $\lambda_{\text{vb}}$ adapted via the Lagrangian Dual Framework (LDF; \cref{app:hyperparameters}).

The supervised loss function $\mathcal{L}_{\text{supervised}}$ is a binary cross entropy between the predicted switch logits and the target values, taken from a high-quality baseline.

\subsection{Unsupervised Training}
\label{sec:unsupervised}

The key challenge of unsupervised training is the computation and propagation of gradients with respect to the switch states. The switch states are binary, and their values change the topology of the graph, meaning that the gradients are not mathematically defined. We therefore have to construct \textit{useful} surrogate gradients that push the states in the right direction in the two places where the induced topology matters: equipotential projection layer and bus power balance computation.

Constructing effective gradients through the equipotential projection layer proved to be challenging. Instead, we omit the projection during training and penalize the voltage differences across closed switches in the loss function. At inference time, when no gradients are needed, we do apply the projection to achieve voltage equality by construction.

The computation of the bus power balance loss depends on the switch decisions which define the equipotential subgraphs. One naive approach is computing the individual bus power imbalances ignoring the flows on the switches and then summing individual imbalances over the subgraphs using \texttt{jax.ops.segment$\_$sum}. However, this approach does not propagate gradients to the indices that define the segments, only to the summands. Instead, we compute the imbalances by explicitly computing the flows on the switches using an iterative method, described in \cref{alg:switch_flow}. The algorithm first computes the step size $\eta$, such that it guarantees asymptotic convergence for the graph Laplacian. It then initializes the switch flows and computes the imbalances without switch flows, followed by $K = 50$ iteration steps, which was empirically found to reach within $1\%$ of the stationary solution. Note that during evaluation the exact computation is used.

There are two paths of gradients from the bus power balance back to the switches: the direct path via the presence of switch states in the iteration of the algorithm, and an indirect path via the voltages that determine the flows on the lines. To achieve effective learning, we tune the ratio between the direct and indirect paths by multiplying the former by a constant hyperparameter $\gamma_\text{pb}$.

The final training modification is the fine-tuning. We found that near-zero post-power-flow bus power imbalances make it difficult for the models to learn switch decisions. This is the motivation for initially training the models without the power-flow layer.

\begin{algorithm}[ht]
\caption{Iterative switch flow computation}
\label{alg:switch_flow}
\begin{algorithmic}[1]
\Require Buses $\mathcal{N}$, oriented switches $\mathcal{S}$, iterations $K = 50$, generations $P_g, Q_g$, demands $P_d, Q_d$, bus shunts $G_{sh}, B_{sh}$, voltages $V$, branch flows $P_{ij}, Q_{ij}$
\Ensure Switch flows $P^s, Q^s \in \mathbb{R}^{|\mathcal{S}|}$ and bus power imbalances $\Delta^p, \Delta^q \in \mathbb{R}^{|\mathcal{N}|}$
\Statex
\State \text{\# Initialize step size, switch flows, and bus imbalances}
\State $d_{\max} \gets \max_{i \in \mathcal{N}} \sum_{e \in \mathcal{S} : i \in e} s_e$
\State $\eta \gets 0.8 / d_{\max}$ \textbf{if} $d_{\max} > 2$ \textbf{else} $0.5$
\For{each oriented switch $e = (i \to j) \in \mathcal{S}$ in parallel}
    \State $P^s_e \gets 0, \quad Q^s_e \gets 0$
\EndFor
\For{each bus $i \in \mathcal{N}$ in parallel}
    \State $\Delta^{p,(0)}_i \gets \sum_{g \in \mathcal{G}_i} P_g - \sum_{d \in \mathcal{D}_i} P_d - G_{sh,i} V_i^2 - \sum_{j \in \Omega_i} P_{ij}$
    \State $\Delta^{q,(0)}_i \gets \sum_{g \in \mathcal{G}_i} Q_g - \sum_{d \in \mathcal{D}_i} Q_d + B_{sh,i} V_i^2 - \sum_{j \in \Omega_i} Q_{ij}$
    \State $\Delta^p_i \gets \Delta^{p,(0)}_i, \quad \Delta^q_i \gets \Delta^{q,(0)}_i$
\EndFor
\Statex
\State \text{\# Iterative switch flow and bus imbalance updates}
\For{$k = 1$ \textbf{to} $K$}
    \For{each oriented switch $e = (i \to j) \in \mathcal{S}$}
        \State $\delta^p_e \gets s_e \eta (\Delta^p_i - \Delta^p_j), \quad \delta^q_e \gets s_e \eta (\Delta^q_i - \Delta^q_j)$
        \State $P^s_e \gets P^s_e + \delta^p_e, \quad Q^s_e \gets Q^s_e + \delta^q_e$
    \EndFor
    \For{each bus $i \in \mathcal{N}$}
        \State $\Delta^p_i \gets \Delta^{p,(0)}_i - \sum_{e = (i \to j) \in \mathcal{S}} P^s_e + \sum_{e = (j \to i) \in \mathcal{S}} P^s_e$
        \State $\Delta^q_i \gets \Delta^{q,(0)}_i - \sum_{e = (i \to j) \in \mathcal{S}} Q^s_e + \sum_{e = (j \to i) \in \mathcal{S}} Q^s_e$
    \EndFor
\EndFor
\State \Return $P^s, Q^s, \Delta^p, \Delta^q$
\end{algorithmic}
\end{algorithm}

\subsection{Semi-Supervised Training}

The supervised loss $\mathcal{L}_{\text{supervised}}$ uses targets from the \emph{Brute Force} baseline on the 37-bus network and the \emph{Random Search} baseline with 100 trials on the 617- and 2000-bus networks. State GNN is conditioned on the switch states predicted by Switch GNN, rather than teacher-forced target switches. We stop the propagation of the gradients from the unsupervised loss to the Switch GNN weights. Similarly to the unsupervised case, we perform fine-tuning of the State GNN weights.

%% file: sections/04_baselines.tex
To evaluate the quality of our model compared to conventional optimization models, we developed a series of baselines by expanding PowerModels.jl~\cite{8442948} using the JuMP~\cite{Lubin2023} modeling language.

\subsection{Fixed Switch States}

This baseline evaluates a given switch configuration without optimizing the switch states themselves. Standalone, it uses the switch configuration from the data, but it is also used as a component of other baselines, conditioned on other switch configurations. It measures the relative importance of the \emph{switch decision variables} versus the \emph{state decision variables}. Since switch states $s_{ij}$ are fixed, the problem is simplified from an MINLP to a continuous nonlinear program (NLP). The remaining continuous \emph{state decision variables} optimize the total thermal overloads in \cref{eq:objective}, subject to constraints defined in \cref{sec:problem_formulation}, using the Ipopt~\cite{IPOPT} solver. 

\subsection{DC-then-AC}
This baseline considers a linear DC-approximation of the MINLP, rendering it a mixed-integer linear programming (MILP) problem that can be solved to global optimality. Here, binary switch states $s_{ij} \in \{0,1\}$ are optimized alongside active power flows formulated with the DC approximation:
\begin{equation}
    P_{ij} = -b_{ij}(\theta_i - \theta_j - \phi_{ij}) \quad \forall (i,j) \in \mathcal{E},
\end{equation}
where $b_{ij}$ is the series susceptance. Voltage magnitudes are fixed at 1.0~p.u., reactive power is neglected, nodal active power balance is enforced with slack generation absorbing dispatch differences, and thermal limits are enforced on active power only: $|P_{ij}| \leq S_{ij}^\text{max} / \kappa + \alpha_{ij}$ ($\alpha_{ij} \ge 0$), where $\kappa$ is a scaling factor that tightens the DC line ratings (purely in active power) to better approximate AC line ratings (in apparent power) and ensure that the DC-based optimization still sees congestion. For the three networks considered in this paper, $\kappa = 2$.
The switch constraints (\cref{eq:sw_p_onoff}--\cref{eq:sw_va}) apply with only active power and voltage angle terms. The resulting MILP is solved using the open-source solver \texttt{Cbc}~\cite{Cbc}. 

After the DC MILP is used to obtain the \emph{switch decision variables}, \emph{Fixed Switch States} is used to determine the \emph{state decision variables}.

\subsection{MINLP}
The mixed-integer nonlinear programming (MINLP) baseline solves the congestion management problem using binary variables for switch states alongside the AC power flow equations described in \cref{sec:problem_formulation}. The MINLP is solved using Juniper~\cite{juniper}, a heuristic nonlinear branch-and-bound solver that decomposes the problem into a sequence of continuous NLP subproblems solved by Ipopt~\cite{IPOPT}. Here, the MINLP solve is attempted up to three times with different warm-start initializations: first by warm-starting switches at a fractional state (0.5) to force branching-and-bounding to occur (since we periodically observed premature termination of the MINLP), then by warm-starting with a DC-based MILP solution, and lastly by warm-starting from the original switch states. The decision variables, objective, and constraints are as follows:

\paragraph{Decision variables}
In addition to the \emph{switch decision variables} and \emph{state decision variables}, MINLP explicitly models power flows on switches, $P_{ij}^\text{sw}$ and $Q_{ij}^\text{sw}$.

\paragraph{Objective}
Minimize the total thermal overload as defined in \cref{eq:objective}.

\paragraph{Switch constraints}

Constraints enforce zero flow when the switch is open:
\begin{align}
    \underline{P}_{ij}^\text{sw} \, s_{ij} \le P_{ij}^\text{sw} &\le \overline{P}_{ij}^\text{sw} \, s_{ij} \quad \forall (i,j) \in \mathcal{S}, \label{eq:sw_p_onoff} \\
    \underline{Q}_{ij}^\text{sw} \, s_{ij} \le Q_{ij}^\text{sw} &\le \overline{Q}_{ij}^\text{sw} \, s_{ij} \quad \forall (i,j) \in \mathcal{S}. \label{eq:sw_q_onoff}
\end{align}
We assume switches have infinite thermal limits. The complex voltages at each of the terminal buses of the switch are coupled via big-$M$ constraints:
\begin{align}
    |V_i - V_j| &\leq M_{ij}^V \cdot (1-s_{ij}) \quad \forall (i,j) \in \mathcal{S}, \label{eq:sw_vm} \\
    |\theta_i - \theta_j| &\leq M^\theta \cdot (1-s_{ij}) \quad \forall (i,j) \in \mathcal{S}, \label{eq:sw_va}
\end{align}
where $M_{ij}^V = \max(V_i^{\max} - V_j^{\min},\, V_j^{\max} - V_i^{\min})$ corresponding to the voltage magnitude constraints (\cref{eq:sw_vm}) is set to be the maximum difference between the maximum and minimum voltage magnitudes, and $M^\theta$ for the voltage angle constraints (\cref{eq:sw_va}) is the maximum voltage angle difference allowed by the optimization.

\paragraph{Thermal limits}
Branch apparent power flows must not exceed the line rating plus the overload slack, similar to~\cref{eq:thermal}.
\paragraph{Power balance}
The power balance, similar to \cref{eq:pb_p,eq:pb_q}, is computed over the nodes rather than equipotential subgraphs, but includes explicit contributions from switch power flows.

\paragraph{Remaining constraints}
The AC branch power flow equations (\cref{eq:pf_p,eq:pf_q}), bus voltage bounds (\cref{eq:v_lim}), generator voltage bounds (\cref{eq:v_set}), and generator power bounds (\cref{eq:p_slack_lim}--\cref{eq:q_gen_lim}) are enforced as described in \cref{sec:problem_formulation}.

\subsection{Random Search}
This baseline randomly samples $T$ ($T \le 2^{|\mathcal{S}|}$) unique trials of switch configuration uniformly from $\{0,1\}^{|\mathcal{S}|}$. For each configuration, the switch states are held fixed and the \emph{Fixed Switch States} baseline is used to determine the \emph{state decision variables}. The converged solution with the lowest objective is used as the final solution. 

\subsection{Brute Force}
This baseline enumerates all possible switch state combinations, solves \emph{Fixed Switch States} for each combination, and returns the converged result with the lowest total overload. For $|\mathcal{S}|$ switches, there exist $2^{|\mathcal{S}|}$ possible combinations of switch states. The solve time of this approach grows exponentially with the number of switches and is only tractable for 37- and 617-bus networks, which contain 3 and 11 switches, respectively.

%% file: sections/05_dataset.tex
Existing open-source datasets focus on problems with controllable generation~\cite{lovett2024opfdatalargescaledatasetsac, opflearn}, and include neither congestion nor switches. We therefore construct synthetic datasets from the Grid Optimization Competition Challenge 3~\cite{goc3} in two stages: synthetic switch placement, followed by congestion generation, similar to the approach in~\cite{pop_pst}. We consider the 37-bus, 617-bus, and 2000-bus systems, with 3, 11, and 15 switches placed, respectively.

We modify the original networks by replacing a small number of lines with switches. To select switch locations we use a two-step heuristic approach: first, we replace each line with a switch and solve 20 trial perturbations with switches both open and closed, and compute the score
\begin{align}
\operatorname{Score}(e) = \bar{s}_e (1 - \bar{s}_e)
   \sum_{\substack{i \in G_e \\ s_i = 0}} (f_{i,1} - f_{i,0})
   \sum_{\substack{i \in G_e \\ s_i = 1}} (f_{i,0} - f_{i,1}),
\end{align}
where $G_e$ is the set of trial perturbations for candidate branch $e$ in which both switch states converge, $s_i = \arg\min_{s \in \{0, 1\}} f_{i,s}$ is the optimal switch state in trial $i$, $\bar{s}_e$ is the mean of $s_i$ across $G_e$, $f_{i,s}$ is the congestion in trial $i$ when the switch state is $s \in \{0, 1\}$, and the sums are taken over trials where the optimal state is $0$ or $1$. The score captures how much changing the switch affects the total congestion, and the variance in optimal switch state, penalizing candidates that either do not reduce congestion, or always result in the same optimal state.

We select up to 30 candidates with the highest scores in each grid, and perform a Vizier~\cite{song2024viziergaussianprocessbandit} search over the candidate locations, selecting the combination with the highest congestion reduction and differences between the baseline performances. Resulting topologies contain isolated switches as well as switches forming chains and trees. The 37-bus grid contains 3 disjoint switches ($D_{\max} = 1$, max component size $2$ buses); the 617-bus grid contains 11 switches forming one 7-bus connected tree ($D_{\max} = 4$, path diameter $4$) and 4 isolated switches; and the 2000-bus grid contains 15 switches forming two 3-bus chains ($D_{\max} = 2$, path diameter $2$) and 11 isolated switches, thereby enabling multi-switch equipotential subgraphs on the two larger grids.

\begin{figure*}[t]
    \centering
    \includegraphics[width=0.99\linewidth]{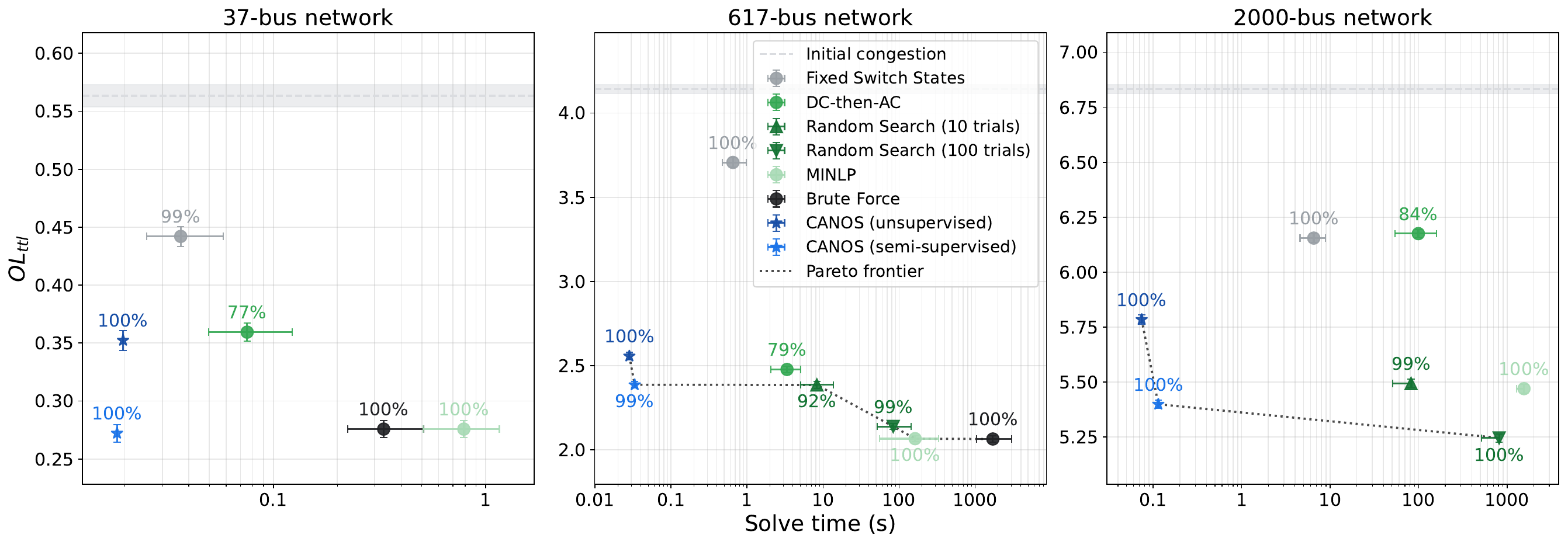}
    \caption{CANOS-Switch models are better at reducing congestion, faster, and have higher convergence rates than DC-then-AC baseline. Total congestion $OL_{\mathrm{ttl}}$ (p.u.) vs solve time (s) for baselines and CANOS-Switch model variants for 37-, 617-, and 2000-bus networks. Percentages represent the convergence of each baseline and model. For fair comparison, the intersection set of converged samples is used to compute the total congestion and solve time. CANOS-Switch variants are shown as blue stars. The dashed line with gray band represents initial congestion with standard error on the mean. Light gray circle represents the Fixed Switch States baseline. Black circle shows the Brute Force baseline, and was not computed for the 2000-bus network because of computational cost. Random Search baselines are shown as dark green triangles, and are omitted from the 37-bus network because it only has 8 distinct configurations. The DC-then-AC and MINLP baselines are shown as green and light green circles. The vertical error bars show the standard error on the mean, and the horizontal error bars mark the 10th and 90th solve/inference time percentiles.}
    \label{fig:pareto}
\end{figure*}

Once switch locations have been fixed, we generate congestion scenarios similarly to~\cite{pop_pst}. The main addition is that each perturbation starts with a random switch configuration. That is followed by the described heteroscedastic load perturbation to avoid concentration of measure~\cite{bau2025principled, klamkin2025pglearn}, reduction of line ratings, and perturbation of generator costs and commitment status, renewable generation bounds, and load cost curves.

We generate 30,000 examples for the 37-bus network, and 100,000 examples for the 617- and 2000-bus networks, which we split into training, validation, and test sets in proportions of 0.9, 0.05, and 0.05, respectively.

%% file: sections/06_metrics.tex
We define the total line overload, $OL_{\mathrm{ttl}}$, the main evaluation metric for congestion. Let $\mathcal{K}$ be the set of all samples in the evaluation set, and define $OL_{\mathrm{ttl}}$ as the apparent power flow which exceeds the branch rating summed over all branches in the grid and averaged over all evaluation samples $k \in \mathcal{K}$:
\begin{align}
    OL_{\mathrm{ttl}} = \frac{1}{|\mathcal{K}|} \sum_{k \in \mathcal{K}} \sum_{(i,j) \in \mathcal{E}}\alpha_{ij, k}.
\end{align}
We also consider $LL_{\max}$, the maximum line loading in the network (in \%), averaged over all evaluation samples $k \in \mathcal{K}$, as defined in~\cite{pop_pst}.
%

In addition, we report constraint violations of voltage bounds, convergence rates of baselines and models, and solve time. We measure baseline solve time on 8-vCPU and CANOS-Switch inference time on a single NVIDIA H100 GPU at batch size~$1$. Since the mathematical solvers we use are not GPU-optimized, measuring their speed on a CPU is a fair comparison. We report all metrics post-power-flow, enforcing generator reactive power limits via PV/PQ bus-type switching and assuming infinite generator capacity on the slack bus.

%% file: sections/07_results.tex
We compare the performance of the two CANOS-Switch variants to the baselines on the test split in \cref{fig:pareto} on the basis of total congestion ($OL_{\mathrm{ttl}}$), solve time, and convergence rates. We use the intersection of examples that converged for all baselines and models to ensure a fair comparison. The convergence rates for individual baselines and models are shown as percentages above or below the markers.

On the basis of $LL_{\max}$, the maximum line loading, our models remain on the Pareto frontier. We omit the plot for simplicity and because neither the baselines nor our models include any term that penalizes maximum line loading in their objectives or loss functions. This is merely a design choice that can be changed if maximum line loading is deemed the more important metric.

The two variants of CANOS-Switch models are the fastest models across all the networks, with the speed advantage increasing with network size and number of switches. Because of their inference speed, all model variants are on the Pareto frontier.

Additionally, the congestion reduction of the semi-supervised models is better than the DC-then-AC baseline. Baselines that improve congestion reduction over the semi-supervised models are multiple orders of magnitude slower, up to four orders of magnitude in the 2000-bus network. Note that, as shown in~\cite{pop_pst}, batching at inference time can further decrease solve time per example by more than an order of magnitude, although the latency remains the same. A limitation to this comparison is that we have not measured the solve times using state-of-the-art commercial solvers, but rather with open-source ones.

It should be noted that our setup is simplified and tailored to studying the effect of switch optimization. Real congestion management problems could consider contingencies and allow other actions such as phase-shifting transformer optimization \cite{pop_pst} to relieve congestion.

A limitation of our models is that they may violate voltage bounds after the final power-flow layer, as shown in \cref{tab:voltage_violations}. Incorporating LDF, power mean aggregation, and shifted-power penalties in training keeps mean worst-bus violations below $0.01$~p.u. across all networks and models.

\begin{table}[h]
\centering
\caption{Post-power-flow bus voltage bound violations for CANOS-Switch models averaged over converged samples: mean violation over all buses (\textbf{Mean}) and worst bus violation (\textbf{Worst}). The baselines satisfy voltage bounds within $10^{-8}$~p.u.}
\label{tab:voltage_violations}
\resizebox{\columnwidth}{!}{%
\begin{tabular}{llcc}
\toprule
\textbf{Grid} & \textbf{CANOS-Switch} & \textbf{Mean (p.u.)} & \textbf{Worst (p.u.)} \\
\midrule
37-bus & unsupervised & $(1.79 \pm 0.09) \times 10^{-4}$ & $0.0044 \pm 0.0002$ \\
      & semi-supervised & $(3.97 \pm 0.21) \times 10^{-4}$ & $0.0082 \pm 0.0003$ \\
\noalign{\vskip\aboverulesep{\color[gray]{0.75}\hrule height 0.3pt}\vskip\belowrulesep}
617-bus & unsupervised & $(3.01 \pm 0.17) \times 10^{-5}$ & $0.0045 \pm 0.0001$ \\
      & semi-supervised & $(9.44 \pm 0.63) \times 10^{-6}$ & $0.0020 \pm 0.0001$ \\
\noalign{\vskip\aboverulesep{\color[gray]{0.75}\hrule height 0.3pt}\vskip\belowrulesep}
2000-bus & unsupervised & $(5.47 \pm 0.18) \times 10^{-6}$ & $0.0056 \pm 0.0001$ \\
         & semi-supervised & $(1.08 \pm 0.04) \times 10^{-5}$ & $0.0078 \pm 0.0001$ \\
\bottomrule
\end{tabular}%
}
\end{table}

We foresee two additional promising directions for future work. The first direction is semi-supervised warm-up. We note that semi-supervised models tend to perform better and require three to four times fewer training steps, but they need labeled examples which are challenging to obtain. The idea is to generate a small number of high-quality solutions and use them during a small number of steps with semi-supervised training to pre-train the model, then continue with the unsupervised training.

The second direction is inference-time search. When generating solutions, we use Switch GNN to generate an initial switch configuration candidate, then perform a beam search from that starting point, using the State GNN model to evaluate each switch configuration. This would allow us to trade off inference speed for potentially improved solution quality.

%% file: sections/08_conclusions.tex
Congestion management ensures reliable operation of power grids, but the associated costs are rising rapidly.
Using topological changes can reduce those costs, but obtaining optimal switch configurations is a challenging problem due to the binary nature of switches.
Existing methods are either too slow or use approximations that result in suboptimal outcomes.

We introduce CANOS-Switch, a GNN-based method for power grid congestion management using switches.
We compare two variants that differ based on the method for learning switch states: unsupervised and semi-supervised.

We find that the unsupervised CANOS-Switch, which requires no training labels, reduces congestion better than the DC-then-AC baseline on the 37- and 2000-bus networks, and slightly worse on the 617-bus network. It has nearly 100\% convergence rates on all three networks, and is three orders of magnitude faster than DC-then-AC on the 2000-bus network.

The semi-supervised CANOS-Switch, which requires labels for training, consistently achieves better congestion reduction than the DC-then-AC across all three synthetic networks. It achieves nearly 100\% convergence rates and is three orders of magnitude faster than the DC-then-AC and four orders of magnitude faster than MINLP on the 2000-bus network.

These advantages make CANOS-Switch a promising alternative to the traditional congestion management methods with the potential to reduce the congestion management costs.

%% file: sections/A2_hyperparameters.tex
\cref{tab:full_hyperparameters} reports the complete architecture, optimizer, power-flow, and constraint-handling configurations for all six evaluated CANOS-Switch models across the 37-, 617-, and 2000-bus networks. For checkpoints tuned with the Lagrangian Dual Framework (LDF), the multiplier $\lambda_{\mathrm{vb}}$ in \cref{eq:vb_loss} is held at $\lambda_0$ prior to the LDF start step (including any interval after fine-tuning begins), and thereafter updated every $k$ steps via $\lambda_{\mathrm{vb}} \leftarrow \operatorname{clip}\!\bigl(\lambda_{\mathrm{vb}} + \mathrm{lr}_{\lambda}\operatorname{clip}(\bar{g}/\varepsilon - 1,\, 0,\, 1),\, 0,\, \lambda_{\max}\bigr)$ with $\varepsilon = 0.006\text{ p.u.}$, where $\bar{g}$ is the $k$-step batch mean of the \emph{unpenalized} per-graph power mean $\bigl(\frac{1}{|\mathcal{N}|}\sum_{i \in \mathcal{N}} v_i^{p_{\text{agg}}}\bigr)^{1/p_{\mathrm{agg}}}$ (in p.u.).

\begin{table*}[t!]
\centering
\caption{Architecture, optimizer, and training hyperparameters for CANOS-Switch models. \textbf{Unsup.} and \textbf{Semi-sup.} denote the unsupervised and semi-supervised variants, respectively; if Switch GNN and State GNN differ, they are shown as Switch GNN $\to$ State GNN.}
\label{tab:full_hyperparameters}
\vspace{4pt}
\resizebox{\textwidth}{!}{%
\begin{tabular}{llcccccc}
\toprule
\textbf{Category} & \textbf{Hyperparameter} & \multicolumn{2}{c}{\textbf{37-bus}} & \multicolumn{2}{c}{\textbf{617-bus}} & \multicolumn{2}{c}{\textbf{2000-bus}} \\
\cmidrule(lr){3-4} \cmidrule(lr){5-6} \cmidrule(lr){7-8}
 &  & \textbf{Unsup.} & \textbf{Semi-sup.} & \textbf{Unsup.}$^\dagger$ & \textbf{Semi-sup.} & \textbf{Unsup.} & \textbf{Semi-sup.} \\
\midrule
Architecture & Latent dimension $h$ (Switch GNN $\to$ State GNN) & $64 \to 64$ & $64 \to 64$ & $128 \to 128$ & $128 \to 128$ & $64 \to 128$ & $128 \to 128$ \\
 & Message-passing steps $n_{\text{mp}}$ (Switch GNN $\to$ State GNN) & $8 \to 16$ & $16 \to 16$ & $8 \to 16$ & $16 \to 16$ & $12 \to 16$ & $16 \to 16$ \\
 & Processor repetitions / relative edge features & $1$ / Yes & $1$ / Yes & $1$ / Yes & $1$ / Yes & $1$ / Yes & $1$ / Yes \\
 & Inner encoder (all use post-layer norm) / processor MLP layers $l$ & $1$ & $1$ & $1$ & $1$ & $1$ & $1$ \\
 & Inner decoder $(h_d, l_d)$ & $(256, 2)$ & $(256, 2)$ & $(256, 2)$ & $(256, 2)$ & $(256, 2)$ & $(256, 2)$ \\
 & Problem-specific encoder / decoder & Linear ($1$) & Linear ($1$) & Linear ($1$) & Linear ($1$) & Linear ($1$) & Linear ($1$) \\
 & Forward sampling / backward STE temp. $(\tau_{\text{samp}}, \tau)$ & $(1.0, 4.0)$ & $(1.0, 8.0)$ & $(1.0, 4.0)$ & $(1.0, 4.0)$ & $(1.0, 1.0)$ & $(1.0, 4.0)$ \\
\midrule
Optimizer \& & Optimizer / Learning rate schedule & \multicolumn{6}{c}{Schedule-Free AdamW / Linear warmup to constant (reset at State GNN fine-tuning)} \\
Schedule & Constant learning rate $\text{lr}_{\text{cte}}$ & $2.20 \times 10^{-4}$ & $1.19 \times 10^{-3}$ & $1.00 \times 10^{-3}$ & $6.46 \times 10^{-4}$ & $1.01 \times 10^{-4}$ & $4.99 \times 10^{-4}$ \\
 & LR warmup steps & $13{,}225$ & $16{,}041$ & $10{,}000$ & $10{,}377$ & $1{,}026$ & $22{,}226$ \\
 & Schedule-Free AdamW $\beta_1$ ($w_{\mathrm{lr\_power}} = 2$) & $0.905$ & $0.957$ & $0.950$ & $0.924$ & $0.954$ & $0.923$ \\
 & Weight decay & $0.0244$ & $0.0305$ & $10^{-4}$ & $0.0051$ & $0.0364$ & $0.0189$ \\
 & Max gradient norm (global norm clip) & $1.96$ & $1.06$ & Off & Off & $1.11$ & $2.64$ \\
 & Gradient checkpointing (activations) & On & On & Off & On & On & On \\
 & Global batch size $b$ ($\text{hardware} \times \text{per-device}$) & $24$ ($1{\times}\text{A100} \times 24$) & $33$ ($1{\times}\text{A100} \times 33$) & $32$ ($8{\times}\text{H100} \times 4$) & $18$ ($1{\times}\text{A100} \times 18$) & $2$ ($1{\times}\text{A100} \times 2$) & $5$ ($1{\times}\text{A100} \times 5$) \\
 & Initial training steps $n_{\text{initial}}$ & $450{,}000$ & $100{,}000$ & $250{,}000$ & $50{,}000$ & $350{,}000$ & $100{,}000$ \\
 & Fine-tune steps $n_{\text{fine-tune}}$ & $50{,}000$ & $100{,}000$ & $150{,}000$ & $150{,}000$ & $150{,}000$ & $100{,}000$ \\
\midrule
Power-Flow \& & Max Newton--Raphson (NR) steps ($Q_g$ limits) & \multicolumn{6}{c}{$10$ (All-At-Once) / ($2$ fwd / $2$ bwd iterative refinement steps)} \\
Losses & NR flat-start initialization & Yes & Yes & Yes & Yes & No & Yes \\
 & NR regression weight $(\lambda_{\text{pfr}}^{\text{init}} \to \lambda_{\text{pfr}}^{\text{end}})$ & $0.24 \to 0.10$ & $0.19 \to 0.10$ & $0.10 \to 0$ & $0.23 \to 0.10$ & $0.05 \to 0$ & $0.18 \to 0.10$ \\
 & NR regression linear decay steps $n_{\lambda_{\text{pfr}}}$ & $500{,}000$ & $200{,}000$ & $400{,}000$ & $200{,}000$ & $500{,}000$ & $200{,}000$ \\
 & Base violation penalty $f_{\text{vp}}$ & $\text{L}_2$ & $\text{L}_1$ & $\text{L}_2$ & $\text{L}_1$ & $\text{L}_1$ & $\text{L}_1$ \\
 & Switch $\text{tanh-RMS}$ grad norm / direct damp $\gamma_{\text{pb}}$ & Off / $0.020$ & --- & On / $0.10$ & --- & Off / $0.047$ & --- \\
 & Supervised switch target (weight $= 1.0$) & --- & Brute Force & --- & Random Search ($100$ trials) & --- & Random Search ($100$ trials) \\
\midrule
Constraints \& & Thermal limit (AC-line weight $w_{\text{th}}$)$^\dagger$ & $20.19$ & $11.42$ & $1.00$ & $6.40$ & $5.93$ & $6.93$ \\
LDF Duals & Voltage bound aggregation $p_{\text{agg}}$ & $11.94$ & $5.10$ & --- & $9.07$ & $3.21$ & $8.66$ \\
 & Voltage shifted-power penalty $p_{\text{pen}}$ & $32.78$ & $28.47$ & --- & $10.53$ & $28.02$ & $13.56$ \\
 & LDF initial / max multiplier $(\lambda_0, \lambda_{\max})$ & $(0.0019, 41.13)$ & $(0.046, 21.44)$ & --- & $(0.758, 28.34)$ & $(0.027, 64.73)$ & $(0.0, 17.62)$ \\
 & LDF dual learning rate $\text{lr}_{\lambda}$ & $0.0248$ & $0.0646$ & --- & $0.0283$ & $0.0051$ & $0.0050$ \\
 & LDF start step / update period $k$ (steps) & $476{,}648 / 755$ & $124{,}210 / 703$ & --- & $59{,}667 / 468$ & $350{,}000 / 837$ & $122{,}955 / 753$ \\
 & LDF constraint tolerance $\varepsilon$ (p.u.) & $0.006$ & $0.006$ & --- & $0.006$ & $0.006$ & $0.006$ \\
\bottomrule
\end{tabular}%
}
\vspace{2pt}
\begin{flushleft}
\footnotesize
$^\dagger$The 617-bus unsupervised model did not use grouped constraint weights or LDF duals (marked ---); all active constraint terms (including AC-line and transformer thermal limits and bus voltage bounds) used default mean aggregation, $\text{L}_2$ penalty, and weight $1.0$.
\end{flushleft}
\end{table*}

%% file: sections/09_ack.tex
The authors would like to thank Tamás Visy, Xiying Liu, Ronja Sauerteig Tollmann, Malte Rohden, Conor O'Malley, Ruben Skorupinski, Jacob Tran, Tim Breitenbach, Marc Hohmann, Felix Tangerding, Valentine Rehn, Stavros Karagiannopoulos, Matthias Bucher, Michael Adamer, and Yanis Tournier for their continued advice on this project and their invaluable input regarding the real-world applicability of our models. We also thank Ferran Alet, Ilan Price, and Andrew El-Kadi for discussions on neural modeling.